\documentclass[lettersize,journal]{IEEEtran}
\usepackage{amsmath,amsfonts}
\usepackage{algorithmic}
\usepackage{array}
\usepackage[caption=false,font=normalsize,labelfont=sf,textfont=sf]{subfig}
\usepackage{textcomp}
\usepackage{hyperref}
\usepackage{stfloats}
\usepackage{amsmath}
\usepackage{url}
\usepackage{verbatim}
\usepackage{multirow} 
\usepackage{graphicx}
\usepackage{booktabs} 
\usepackage{colortbl}
\usepackage{xcolor}

\hypersetup{
    colorlinks=true,    
    linkcolor=blue,     
    citecolor=blue,     
    filecolor=magenta,  
    urlcolor=cyan       
}

\def\BibTeX{{\rm B\kern-.05em{\sc i\kern-.025em b}\kern-.08em
    T\kern-.1667em\lower.7ex\hbox{E}\kern-.125emX}}
\usepackage{balance}
\begin{document}
\title{MOSAIC: Mars-Oriented Semantic Adaptive Image Compression Transmission via Feature Calibration}
\author{Junjie Li, Miyu Li, Jiawei Wang, Yu Liu,~\IEEEmembership{Member,~IEEE,} and Yumei Wang,~\IEEEmembership{Member,~IEEE} \\
 

\thanks{Junjie Li, Miyu Li, Yu Liu, and Yumei Wang are with School of Artificial Intelligence, Beijing University of Posts and Telecommunications (BUPT), Beijing, China. \textit{Corresponding author: Yu Liu} (liuy@bupt.edu.cn).}

\thanks{Jiawei Wang is with the State Key Laboratory of Networking and Switching Technology, BUPT, Beijing, China.}
}


\maketitle

\begin{abstract}
Transmitting scientific images from Mars is throttled by interplanetary communication, hindering scientific discovery and timely navigation decisions. Semantic communication offers a promising paradigm to alleviate bandwidth pressure by prioritizing the most critical semantic features for transmission. However, existing methods for semantic importance evaluation are often computationally expensive or inflexible for resource-constrained exploratory rovers. To address this, we propose the MOSAIC framework for efficient interplanetary image transmission. MOSAIC employs a deep residual encoder to generate a compact latent representation. Then, we integrate a lightweight, data-driven feature calibration module that identifies what information is critical via channel attention and where it is located via spatial attention. These learned attention weights are used to calibrate features at the transmitter to prioritize salient information, and to perform learned noise suppression on the received signal at the receiver side. Experimental results on Mars surface image datasets demonstrated that MOSAIC outperforms state-of-the-art methods in terms of PSNR, SSIM, and LPIPS.

\end{abstract}



\section{Introduction}
\label{sec:intro}
Mars exploration missions mainly rely on image data transmitted back to Earth for scientific analysis and navigation decisions \cite{li2025marswin,li2026learning}. However, the interplanetary communication link is a major bottleneck due to extreme latency and low bandwidth, which directly limit the operational efficiency \cite{jiang2025high,chen2025secure}. Although standard compression techniques are employed, they are semantically blind and fundamentally constrained by information-theoretic limits. Lossless methods are bound by the statistical entropy of source data, while lossy methods face a hard trade-off in rate-distortion performance, making them fail to meet the aggressive compression demands \cite{wang2026rate}.


Semantic communication (SemCom) has emerged as a promising paradigm due to the improvement in the representation power of deep neural networks \cite{wang2026llm}. Instead of transmitting bit-by-bit, SemCom focuses on conveying task-relevant semantic information, thereby drastically reducing the data volume required for reconstruction at the receiver side \cite{zhu2026scene}. SemCom is most effectively implemented through Deep Joint Source Channel Coding (DeepJSCC) \cite{bourtsoulatze2019deep}, which has demonstrated impressive performance in data compression and noise resistance \cite{ zhang2023predictive}. Subsequent works have explored more powerful neural network architectures \cite{guo2026light,zhang2025progressive}. For example, Yang \textit{et al.} \cite{yang2025swinjscc} leverage the hierarchical structure and shift-invariant nature of the Swin Transformer to better capture long-range dependencies and local features. Others have incorporated generative approaches, such as diffusion models, to improve the quality of image reconstruction \cite{wu2024cddm}. The applicability of such methods is also being explored in satellite remote sensing \cite{cao2026s,chen2025free}. For example, Chen \textit{et al.} \cite{chen2025free} employed a vector-quantized variational autoencoder to extract essential features for satellite communication. 

\begin{figure*}[tbp] \centering
    \includegraphics[width=0.92\textwidth]{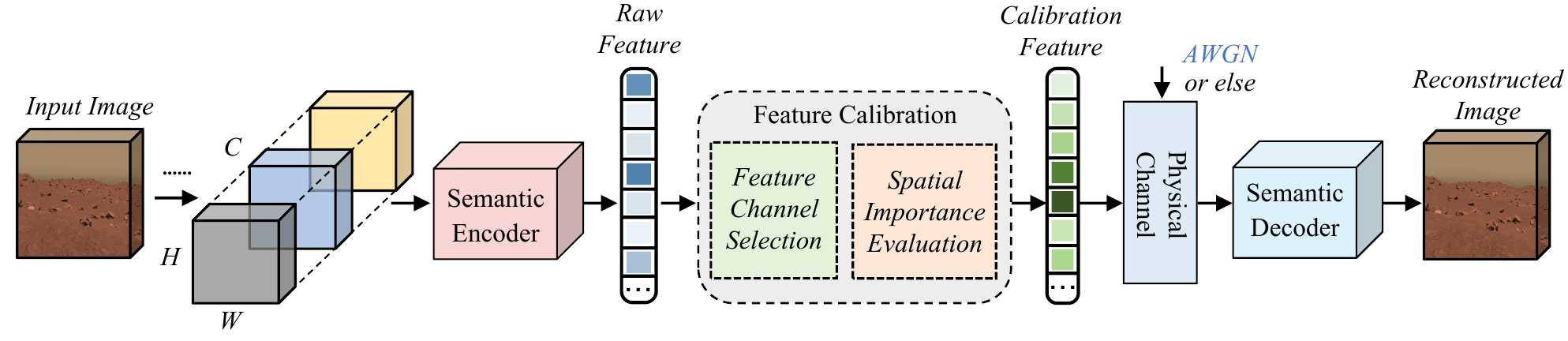}
    \caption{The pipeline of our MOSAIC.} \label{framework}
\end{figure*}

However, many JSCC methods treat all data parts with uniform importance, overlooking the inherent heterogeneity in information significance. Recognizing this, a new wave has shifted toward importance-aware transmission. For example, the framework by Wang \textit{et al.} \cite{wang2024feature} selectively transmits task-relevant features based on the task-oriented semantic spectral efficiency (TOSSE) metric, while others utilize semantic segmentation mask to prioritize critical regions \cite{cao2025importance} or employ attention mechanisms to select key features \cite{jiang2025high}. To further optimize resource efficiency, Wu \textit{et al.} \cite{wu2024semantic} refine this region-aware approach by transmitting Regions of Interest (ROI) and non-ROI through different sub-networks to balance high-fidelity reconstruction with communication overhead. Parallel to these communication schemes, pioneering efforts have also been made in planetary vision. Xu \textit{et al.} \cite{liu2026mars,ding2022learning} proposed a semantic-informed quality enhancement model for Martian surface topography. Despite the effectiveness of these existing methodologies, their architectures and computational costs are often prohibitive for deployment on resource-constrained Mars rovers \cite{li2025m,li2026self}. Furthermore, their definitions of \textit{semantic importance} are typically static or rule-based, failing to generalize to the unpredictable and highly dynamic geological features encountered during actual Martian exploration.

In this letter, we propose a Mars-Oriented Semantic Adaptive Image Compression (MOSAIC) Transmission framework via Adaptive Feature Calibration. Its core is a dual-attention module that evaluates \textit{what} information is critical and \textit{where} it is located. At the transmitter side, these attention maps recalibrate the features to prioritize salient information. At the receiver side, they are reused to guide semantic-aware noise suppression, avoiding the over-smoothing. Experimental results on the Martian dataset show that MOSAIC significantly outperforms existing SOTA methods in PSNR, SSIM and LPIPS, achieving superior visual quality and preserving critical details, especially under challenging channel conditions.

\section{MOSAIC Framework}
\label{sec:format}

\subsection{MOSAIC Overview}

As illustrated in \autoref{framework}, the key stages of MOSAIC framework are as follows:


\begin{itemize}
    \item Semantic Encoding. A deep residual network, $\mathcal{E}_{enc}$ serves as a feature extractor. It distills the input image $\boldsymbol{x}$ into a compact features tensor, where $\boldsymbol{s} = \mathcal{E}_{enc}(\boldsymbol{x})$.
    \item Adaptive Feature Calibration. It computes a channel attention weights $\boldsymbol{w}$ and a spatial attention map $\boldsymbol{a}$. These weights are used to recalibrate the semantic feature, dynamically amplifying salient features and suppressing redundancy: $\boldsymbol{s}_{cal} = \boldsymbol{s} \odot \boldsymbol{w} \odot \boldsymbol{a}$.
    \item Channel Transmission. The calibrated tensor is then transmitted over the simulated noisy channel. This transmission process can be formulated as: $\boldsymbol{\hat{s}}_{cal} = \boldsymbol{h} \odot \boldsymbol{s}_{cal} + \boldsymbol{n}$.
    \item Decoding and Recovery. At the receiver, the transmitted tensor is then decoded by the semantic decoder $\mathcal{D}_{dec}(\cdot)$, which progressively reconstructs the high-fidelity image, ensuring visual information recovery.
\end{itemize}

\subsection{Encoder-Decoder Architecture}
\begin{figure}[thbp] \centering
    \includegraphics[width=0.42\textwidth]{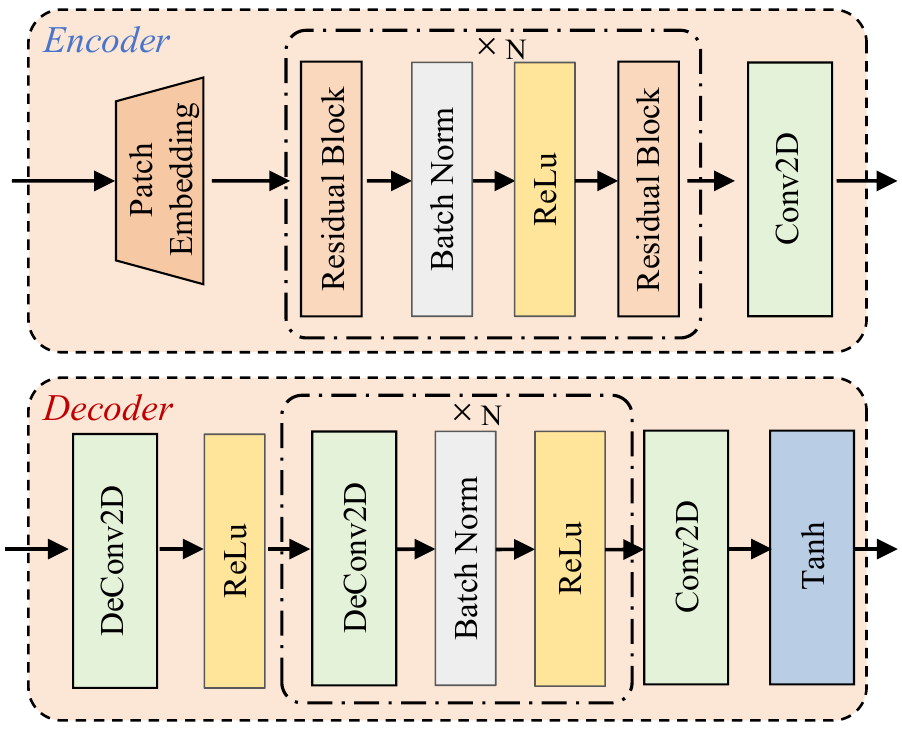}
    \caption{Encoder-Decoder Architecture.} \label{encoder}
\end{figure}

As shown in \autoref{encoder}, the MOSAIC framework comprises a semantic encoder ($\mathcal{E}_{enc}$) and a corresponding decoder ($\mathcal{D}_{dec}$). The input image can be represented as $\boldsymbol{x} \in \mathbb{R}^{B \times 3 \times H \times W}$, where $B$ is the batch size, and $H$, $W$ represent the height and width, respectively. The encoder processes the input image $\boldsymbol{x}$ through a cascade of downsampling layers, including strided convolutions and pooling. This structure reduces spatial resolution while expanding the feature channel depth, generating a series of feature maps at increasing levels of semantic abstraction. To enable the network to learn these complex abstractions, the encoder is constructed from residual blocks (ResBlocks). Skip connections within these blocks are crucial for mitigating the vanishing gradient problem, ensuring the stable training. The final stage of the encoding process is the bottleneck layer, where a final convolution projects the high-dimensional feature tensor into a compact latent code $\boldsymbol{s} \in\mathbb{R}^{B\times C_b\times H^{\prime}\times W^{\prime}}$, where $C_b$ is the predefined bottleneck channel dimension. The semantic decoder, $\mathcal{D}_{dec}$, is designed to take the latent feature tensor and progressively upsamples it using a series of transposed convolutions to reconstruct the final image. The detailed layer-by-layer configuration of both the encoder and decoder is provided in \autoref{tab:mosaic_architecture}.

 
\begin{table*}[h!]
\centering
\caption{The architecture of MOSAIC. $C_b$ denotes the number of bottleneck channels. $\eta$ represents the keep ratio in channel selection. DeConv represents Transposed Convolution.}
\label{tab:mosaic_architecture}
\begin{tabular}{c|c|l|c}
\hline
\textbf{Component} & \textbf{Stage} & \textbf{Operations Details} & \textbf{Output Size} \\ \hline
\multirow{5}{*}{\textbf{Encoder}} 
& \textit{Enc-1} & $7 \times 7$ Conv, Stride $2$, BN, ReLU & $64 \times H/2 \times W/2$ \\ \cline{2-4} 
& \textit{Enc-2} & $3 \times 3$ MaxPool, Stride $2$, ResBlock ($64,64$) & $64 \times H/4 \times W/4$ \\ \cline{2-4} 
& \textit{Enc-3} & $3 \times 3$ Conv, Stride $2$, BN, ReLU, ResBlock ($128,128$) & $128 \times H/8 \times W/8$ \\ \cline{2-4} 
& \textit{Enc-4} & $3 \times 3$ Conv, Stride $2$, BN, ReLU, ResBlock ($256,256$)& $256 \times H/16 \times W/16$ \\ \cline{2-4} 
& \textit{Bottleneck} & ResBlock ($256, 128$), $1 \times 1$ Conv & $\eta \times C_b \times H/16 \times W/16$ \\ \hline
\multirow{5}{*}{\textbf{Decoder}} 
& \textit{Dec-1} & $4 \times 4$ DeConv, Stride $2$, ReLU & $128 \times H/8 \times W/8$ \\ \cline{2-4} 
& \textit{Dec-2} & $4 \times 4$ DeConv, Stride $2$, BN, ReLU & $64 \times H/4 \times W/4$ \\ \cline{2-4} 
& \textit{Dec-3} & $4 \times 4$ DeConv, Stride $2$, BN, ReLU & $32 \times H/2 \times W/2$  \\ \cline{2-4} 
& \textit{Dec-4} & $4 \times 4$ DeConv, Stride $2$, BN, ReLU & $16 \times H \times W$ \\ \cline{2-4} 
& \textit{Output} & $3 \times 3$ Conv, ReLU, $3 \times 3$ Conv, Tanh & $3 \times H \times W$ \\ \hline
\end{tabular}
\end{table*}

\subsection{Adaptive Feature Calibration}
\begin{figure}[thbp] \centering
    \includegraphics[width=0.49\textwidth]{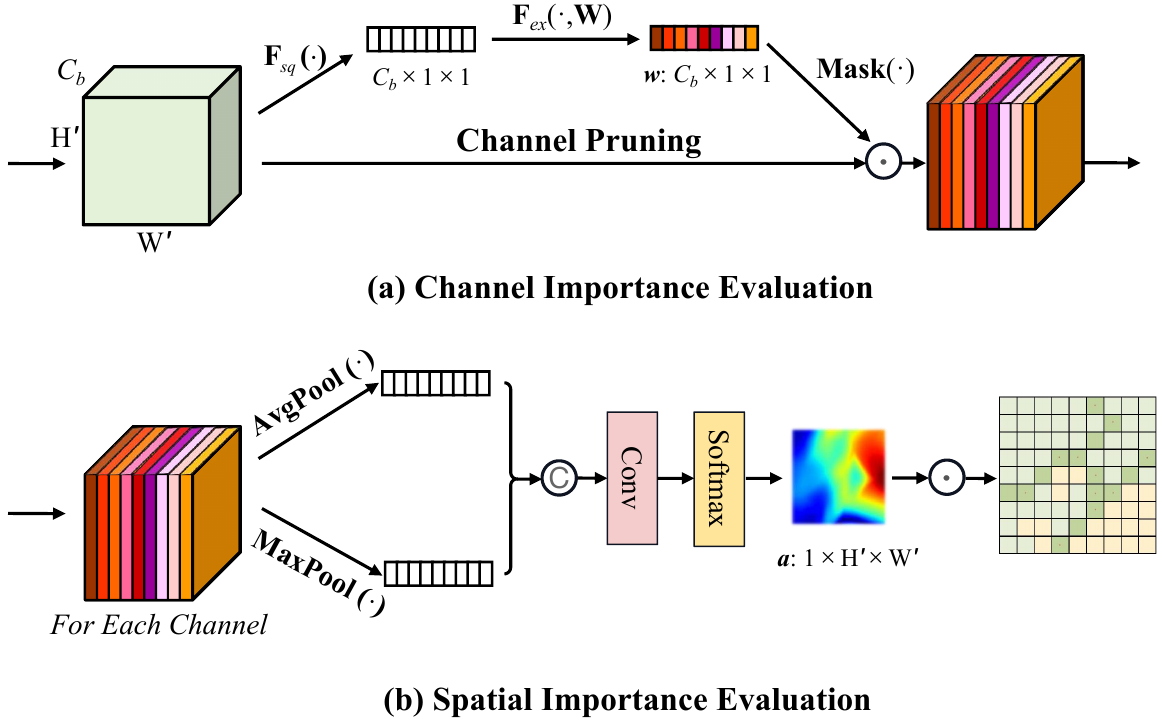}
    \caption{Adaptive Feature Calibration (AFC) module design.} \label{afc}
\end{figure}

Martian images often exhibit inherent informational heterogeneity, containing redundant or less critical features \cite{li2025m}. Transmitting all regions with uniform fidelity represents an inefficient use of the constrained interplanetary bandwidth. To address this, we introduce Adaptive Feature Calibration (AFC) module, as illustrated in \autoref{afc}. This module is responsible for assessing the semantic importance before transmission. It operates by generating two attention maps: a channel-wise vector $\boldsymbol{w}$ and a spatial map $\boldsymbol{a}$.

\subsubsection{Channel Importance Evaluation}
We first evaluate the importance of each feature channels. The goal is to produce a content-aware channel weight vector, where each element represents the importance of the channel. 

\textbf{Squeeze.} This step embeds the global spatial context of each channel into a single descriptor. Global Average Pooling (GAP) is applied to each channel of the latent tensor $\boldsymbol{s}$ to compute a channel-wise statistic $u_c$: 
\begin{equation}
\label{eq:squeeze}
u_c = {F}_{sq}(\boldsymbol{s}_c) = \frac{1}{H' \times W'} \sum_{i=1}^{H'} \sum_{j=1}^{W'} \boldsymbol{s}_{c}(i, j).
\end{equation}

\textbf{Excitation.} To model the non-linear interdependencies between channels, the resulting vector of statistics $\boldsymbol{u} = [u_1,u_2,\cdots,u_{C_b}]$ is passed through a lightweight bottleneck MLP. This yields the final channel importance vector $\boldsymbol{w}$:

\begin{equation}
\label{eq:excitation}
\boldsymbol{w} = F_{ex}(\boldsymbol{u}) = \sigma( \mathbf{W_2} \delta( \mathbf{W_1} \boldsymbol{u} ) ),
\end{equation}
where $\mathbf{W_1}\in \mathbb{R}^{\frac{C_b}{r}\times C_b}$ and $\mathbf{W_2}\in \mathbb{R}^{C_b \times  \frac{C_b}{r}}$ are the weights of the MLP layers, $r$ is the reduction ratio, $\delta$ is the ReLU activation, and $\sigma$ is the Sigmoid activation.

\textbf{Channel Pruning.} This importance vector $\boldsymbol{w}$ enables a channel pruning operation, where a keep-ratio parameter $\eta \in [0,1]$ determines the \textit{Top-k} channels to preserve ($k = \left \lfloor \eta \cdot C_b \right \rfloor $). Let $\mathcal{I}_k$ be the set of indices corresponding to these \textit{Top-k} channels. A binary mask $\boldsymbol{M} \in \{0,1\}^{B \times C_b \times 1 \times 1}$ is generated, where $M_c = 1$ \textit{if} $c \in \mathcal{I}_k$, and $0$ otherwise. The feature tensor is then pruned by applying this mask:
\begin{equation}
\label{eq:hard_selection}
\boldsymbol{s}_{pruned} = \boldsymbol{s} \odot \boldsymbol{M},
\end{equation}
where $\odot$ denotes element-wise multiplication. 

\subsubsection{Spatial Importance Evaluation}

To complement the channel-wise analysis, this module identifies the most informative spatial regions by generating a spatial attention map $\boldsymbol{a} \in \mathbb{R}^{B\times 1 \times H^{\prime} \times W^{\prime}}$. The process begins by aggregating feature information using parallel average-pooling and max-pooling operations. The two resulting 2D maps
$\left[ P_{avg},P_{max} \right] \in \mathbb{R}^{B \times 2\times H^{\prime} \times W^{\prime}}$ are then processed by a standard $7 \times 7$ convolutional layer to merge the spatial information. Then, a Sigmoid function generates the final spatial attention map:

\begin{equation}
\label{eq:spatial_attention}
\boldsymbol{a} = \sigma( f^{7 \times 7}( [\text{AvgPool}(\boldsymbol{s}); \text{MaxPool}(\boldsymbol{s})] ) ),
\end{equation}
where $f^{7\times7}$ represents the convolution operation. The latent tensor is recalibrated by both attention maps:
\begin{equation}
\label{eq:soft_selection}
\boldsymbol{s}_{cal} = \boldsymbol{s}_{pruned} \odot \boldsymbol{a}.
\end{equation}

\subsubsection{Receiver-Side Noise Suppression}
The transmitted tensor $\boldsymbol{s}_{cal}$ is inevitably corrupted by channel noise, yielding $\hat{\boldsymbol{s}}_{cal}$ at the receiver. MOSAIC reuses the transmitted spatial attention map $\boldsymbol{a}$ (received as $\hat{\boldsymbol{a}}$) for semantic-guided noise suppression. Specifically, the received features are modulated via residual attention before decoding:
\begin{equation}
\label{eq:guided_denoising}
\hat{\boldsymbol{s}}_{res} = \hat{\boldsymbol{s}}_{cal} \odot ( 1 + \hat{\boldsymbol{a}} ),
\end{equation}
where the semantics-enhanced representation $\hat{\boldsymbol{s}}_{res}$ is subsequently fed into the decoder $\mathcal{D}_{dec}$.

\subsection{Loss Function}
The entire MOSAIC framework, encompassing the encoder $\mathcal{E}_{enc}$ (with parameters $\boldsymbol{\theta}_e$) and the decoder $\mathcal{D}_{dec}$ (with parameters $\boldsymbol{\theta}_d$), is trained end-to-end. The training objective is to find the optimal network parameters ($\boldsymbol{\theta}_e^{\star}$,$\boldsymbol{\theta}_d^{\star}$) that minimize the expectation of a composite loss function over the distribution of training data and channel noise:

\begin{equation}
\label{eq:optimization_objective}
(\boldsymbol{\theta}_e^\star, \boldsymbol{\theta}_d^\star) = \arg\min_{\boldsymbol{\theta}_e, \boldsymbol{\theta}_d} \mathbb{E}_{\boldsymbol{x}, \boldsymbol{n}} [\mathcal{L}(\boldsymbol{x}, \boldsymbol{\hat{x}})],
\end{equation}
where $\hat{\boldsymbol{x}}=\mathcal{D}_{dec}(\hat{\boldsymbol{s}}_{cal})$ is the final reconstructed image. The overall loss is a weighted sum of three components:
\begin{equation}
\label{eq:total_loss}
\mathcal{L} = \lambda_{1}\mathcal{L}_{Recon} + \lambda_{2}\mathcal{L}_{Spar} + \lambda_{3}\mathcal{L}_{Var}.
\end{equation} 

The \textit{Reconstruction Loss}, $\mathcal{L}_{Recon}$, is the MSE between the original image $\boldsymbol{x}$ and the reconstructed image $\hat{\boldsymbol{x}}$. To guide the attention mechanism, we introduce two regularization terms on the attention map. The \textit{Sparsity Loss}, $\mathcal{L}_{Spar} = ||\boldsymbol{a}||_1$, penalizes the $L_1$ norm of the map to encourage focus on the critical regions. The \textit{Variation Loss}, $\mathcal{L}_{Var}$, promotes spatial smoothness by penalizing the gradients between adjacent elements, encouraging contiguous attention areas.

\section{Experimental Results}
\label{sec:pagestyle}
\subsection{Experimental Setup}
We train and evaluate our proposed MOSAIC framework on a mixed Mars image dataset of over $13,800$ images. This dataset is composed of both real-world images from the China ZhuRong rover\footnote{The source images are available at: https://moon.bao.ac.cn.} and simulated images for SimMars6k \cite{ma2024automated}. The weights in our composite loss function, $\lambda_1$, $\lambda_2$ and $\lambda_3$, are empirically set to 1, $1 \times 10^{-3}$ and $1 \times 10^{-4}$, respectively. 

\subsection{Experimental Evaluation}
The compression transmission rate in our experimental design is measured in bits per pixel (\textit{bpp}), defined as the ratio of the size of the transmitted feature tensor to the total number of pixels in the input image \cite{liao2025image}. Specifically, for an input image of size $3 \times H \times W$ and a latent code of size $C_b \times H^{\prime} \times W^{\prime}$, the \textit{bpp} is: ${bpp} = \frac{\eta \times C_b \times H^{\prime} \times W^{\prime}}{3 \times H \times W}$ (In current design, $H = W = 512$, $H^{\prime}  = W^{\prime} =32$). 

\noindent \textbf{Metrics evaluation.} To simulate the harsh interplanetary channel, the SNR for each training batch is uniformly sampled from the range of $[-10, 10]$ dB according to \cite{cai2025deep}. The performance comparisons under AWGN channel are presented in \autoref{mosaic_table}. The advantage of MOSAIC is particularly pronounced at extremely low bitrates. At the \textit{bpp} of approximately $1/48$, MOSAIC achieves a PSNR of $29.54$ dB, surpassing the ASEJSCC, by a margin of $0.83$ dB. More importantly, this gain is reflected in the perceptual metrics (LPIPS), indicating an enhanced ability to preserve structural integrity and semantic information. As the transmission rate increases, the performance gap between methods naturally narrows, yet MOSAIC maintains a robust lead. At the \textit{bpp} of $1/6$, our framework still outperforms ASEJSCC by $0.68$ dB in PSNR while also achieving the highest SSIM and lowest LPIPS scores.


\begin{table*}[ht]
\centering
\small
\caption{Performance comparison across various transmission rates (bpp) under simulated AWGN channels. Performance is evaluated in terms of PSNR (dB) ($\uparrow$), SSIM ($\uparrow$), and LPIPS ($\downarrow$).} 
\label{mosaic_table}
\begin{tabular}{c|ccc|ccc|ccc|ccc}
\toprule
\multirow{2}{*}{\textbf{AWGN}} & \multicolumn{3}{c}{$bpp \approx 0.021$ ($1/48$)} & \multicolumn{3}{c}{$bpp \approx 0.042$ ($1/24$)} & \multicolumn{3}{c}{$bpp \approx 0.083$ ($1/12$)} & \multicolumn{3}{c}{$bpp \approx 0.167$ ($1/6$)} \\ 
 &\cellcolor{red!25}{PSNR} &\cellcolor{red!25}{SSIM} &\cellcolor{blue!25}{LPIPS} &\cellcolor{red!25}{PSNR} &\cellcolor{red!25}{SSIM} &\cellcolor{blue!25}{LPIPS} &\cellcolor{red!25}{PSNR} &\cellcolor{red!25}{SSIM} &\cellcolor{blue!25}{LPIPS}&\cellcolor{red!25}{PSNR} &\cellcolor{red!25}{SSIM} &\cellcolor{blue!25}{LPIPS} \\
\midrule
BPG+LDPC & 15.53 & 0.882 & 0.648 & 21.47 & 0.933 & 0.529 & 26.82 & 0.945 & 0.473 & 29.51 & 0.962 & 0.411 \\
DeepJSCC \cite{bourtsoulatze2019deep} & 27.10 & 0.946 & 0.451 & 28.85 & 0.954 & 0.428 & 30.60 & 0.961 & 0.365 & 32.25 & 0.972 & 0.301 \\
ADJSCC \cite{xu2022wireless} & 27.83 & 0.952 & 0.440 & 30.87 & 0.968 & 0.395 & 31.88 & 0.979 & 0.339 & 32.91 & 0.985 & 0.295 \\
ASEJSCC \cite{jiang2025high} & 28.71 & 0.959 & 0.422 & 30.80 & 0.978 & 0.371 & 32.65 & 0.986 & 0.305 & 34.02 & 0.990 & 0.258 \\
\rowcolor{gray!20}
MOSAIC (Ours) & \textbf{29.54} & \textbf{0.969} & \textbf{0.408} & \textbf{31.95} & \textbf{0.986} & \textbf{0.323} & \textbf{33.49} & \textbf{0.991} & \textbf{0.289} & \textbf{34.70} & \textbf{0.993} & \textbf{0.238} \\
\bottomrule
\end{tabular}
\end{table*}

\begin{figure}[thbp] \centering
    \includegraphics[width=0.48\textwidth]{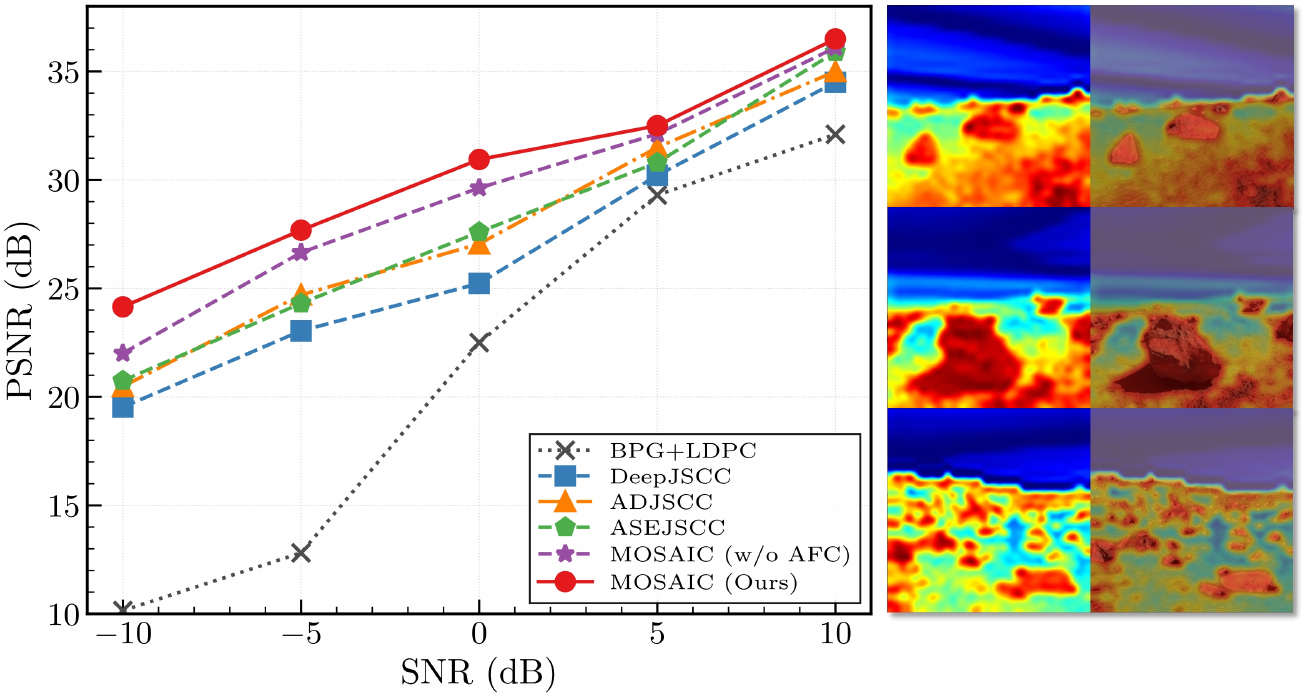}
    \caption{Performance evaluation and visualization. (a) Left: PSNR performance under Rayleigh fading channel for different methods $(bpp = 1/12)$. (b) Right: Visualization of attention maps generated by the AFC module.} \label{fig:snr_curve}
\end{figure}

To further investigate the robustness of our framework, we evaluate its performance across a continuous spectrum of channel qualities. \autoref{fig:snr_curve} illustrates the performance across different SNRs under Rayleigh fading channel (at fixed compression rate $bpp = 1/12$). The results highlight a clear contrast between the traditional separate coding scheme and the JSCC-based approaches. The BPG+LDPC baseline exhibits a clear ``cliff effect''. Its performance collapses at negative SNRs and exhibits a dramatic PSNR surge as the SNR increases from $-5$ dB to $0$ dB. In contrast, JSCC methods demonstrate graceful degradation, maintaining reasonable image quality. 

To explicitly isolate the contribution of the AFC module, an ablation variant, MOSAIC (\textit{w/o} AFC), is included. The full MOSAIC framework consistently outperforms its variant across the entire SNR range. This performance gap is most pronounced at the extreme low SNR of $-10$ dB, where MOSAIC achieves $24.15$ dB, outperforming the ablation variant by $2.14$ dB. This quantitative gain is qualitatively supported by the attention heatmaps in \autoref{fig:snr_curve}. As visualized, the AFC module effectively filters out semantically redundant regions (\textit{e.g.}, the sky) and adaptively reallocates limited transmission energy to scientifically critical geological textures. This highlights that the most informative semantic components are preserved, thereby significantly enhancing the overall system robustness even when the channel is severely degraded.


\noindent \textbf{Backbone versatility and ablation study}. To investigate the framework's versatility, we evaluate MOSAIC across various backbone configurations, as summarized in \autoref{tab:backbone_agnostic}. The results demonstrate that MOSAIC is backbone-agnostic, maintaining competitive performance across different architectures. Specifically, while the Swin-T (ViT) backbone achieves the highest PSNR of $36.15$ dB, it incurs a substantial computational burden with $114.6$ G FLOPs and a latency of $245.8$ ms. Our Autoencoder-based backbone strikes an optimal balance, achieving a high PSNR of $35.82$ dB while maintaining the lowest FLOPs and latency. Ablation results further reveal that the AFC module provides a $0.71$ dB PSNR gain with an increase of only $0.01$ M parameters and $0.001$ G FLOPs. Although MobileNetV3 offers a smaller parameter footprint, its fragmented operator structure leads to a slight increase in latency and a drop in reconstruction quality.

\begin{table}[htbp]
\centering
\caption{Ablation study on backbone architectures within the MOSAIC framework (evaluated at $bpp=1/12$, $SNR=10$dB).}
\label{tab:backbone_agnostic}
\begin{tabular}{lcccc}
\toprule
\textbf{Backbone} & \textbf{PSNR} & \textbf{Params (M)} & \textbf{FLOPs (G)} & \textbf{Latency (ms)} \\ \midrule
ResNet-50 & 34.68 & 25.6 & 48.5 & 92.4 \\
Swin-T (ViT) & 36.15 & 48.3 & 114.6 & 245.8 \\
MobileNetV3 & 35.75 & \textbf{5.4} & 22.1 & 51.7 \\
\midrule
\rowcolor[HTML]{EFEFEF} 
Ours (\textit{w/} AFC) & 35.82 & 12.5 & \textbf{18.2} & \textbf{45.2} \\
\rowcolor[HTML]{EFEFEF} 
Ours (\textit{w/o} AFC) & 35.11 & 12.49 & 18.199 & 44.2 \\
\bottomrule
\end{tabular}
\end{table}

\noindent \textbf{Hyper-parameters sensitivity analysis.} To validate the robustness of the hyper-parameters in \autoref{eq:total_loss}, we conduct a parameter sensitivity analysis in \autoref{tab:sensitivity}. We observe that the reconstruction performance is relatively stable across several orders of magnitude for $\lambda_2$ and $\lambda_3$. Specifically, $\lambda_2=1\times10^{-3}$ provides the best balance between feature sparsity and detail preservation, while $\lambda_3=1\times10^{-4}$ effectively suppresses artifacts in harsh channel conditions without over-smoothing the Martian surface textures. 

\begin{table}[htbp]
\centering
\caption{Parameter sensitivity analysis of loss weights (Evaluated at $bpp=1/12$, $SNR=10$dB).}
\label{tab:sensitivity}
\begin{tabular}{ccccc}
\toprule
$\lambda_1$ & $\lambda_2$ & $\lambda_3$ & PSNR (dB) & SSIM \\ \midrule
1 & $1 \times 10^{-2}$ & $1 \times 10^{-4}$ & 35.12 & 0.985 \\
1 & $1 \times 10^{-4}$ & $1 \times 10^{-4}$ & 35.65 & 0.993 \\ \midrule
1 & $1 \times 10^{-3}$ & $1 \times 10^{-3}$ & 35.34 & 0.988 \\

1 & $1 \times 10^{-3}$ & $1 \times 10^{-5}$ & 35.78 & 0.995 \\  \midrule
\rowcolor[HTML]{EFEFEF} 
\textbf{1} & $\mathbf{1 \times 10^{-3}}$ & $\mathbf{1 \times 10^{-4}}$ & \textbf{35.82} & \textbf{0.996} \\
\bottomrule
\end{tabular}
\end{table}

\noindent \textbf{Limitations and Future Works.} Despite its efficiency, MOSAIC's current reliance on a fixed keep-ratio $\eta$ limits its flexibility in time-varying channels. Additionally, the loss function weights are pre-optimized and remain static during inference. Future work will incorporate CSI-adaptive mechanisms to enhance robustness against volatile channel conditions. 




\section{Conclusion}
\label{sec:typestyle}
In this letter, we have proposed MOSAIC to address the challenges of robust image transmission over the constrained interplanetary link. The MOSAIC framework is built upon a deep residual autoencoder to extract compact semantic representations. Our adaptive feature calibration module recalibrates features at the transmitter to prioritize salient information via dual attention map. Experimental results have demonstrated that our proposed MOSAIC framework significantly outperforms both classical separated source-channel coding schemes and other state-of-the-art Deep JSCC methods across a wide range of channel conditions and transmission rates.




\bibliography{myref}
\bibliographystyle{IEEEtran}







\end{document}